\documentclass[12pt,a4paper]{article}

\usepackage[utf8]{inputenc}
\usepackage[T1]{fontenc}
\usepackage{lmodern}
\usepackage[british]{babel} 

\usepackage{setspace}
\usepackage{parskip}

\usepackage{amsmath}
\usepackage{amsfonts}
\usepackage{amssymb}
\usepackage{mathtools}

\usepackage{graphicx}
\usepackage{float}
\usepackage{subcaption}

\usepackage{tikz}
\usetikzlibrary{positioning,shapes,arrows,arrows.meta,calc,fit,backgrounds}

\usepackage{pgfplots}
\pgfplotsset{compat=1.18}

\usepackage{booktabs}
\usepackage{array}
\usepackage{multirow}
\usepackage{tabularx}

\usepackage{algorithm}
\usepackage{algorithmic}

\usepackage{csquotes}
\usepackage[backend=biber,style=authoryear,url=true,doi=false,eprint=false,maxnames=99,maxcitenames=2]{biblatex}

\usepackage[colorlinks=true, linkcolor=blue, citecolor=blue, urlcolor=blue]{hyperref}
\usepackage{cleveref}

\usepackage{listings}
\usepackage{geometry}

\AtEveryBibitem{%
  \clearfield{note}%
  \clearfield{pagetotal}%
  \clearfield{pages}%
  \clearfield{isbn}%
  \clearfield{issn}%
  \clearfield{archivePrefix}%
  \clearfield{eprint}%
  \clearfield{primaryClass}%
  \clearname{editor}%
  \clearfield{urldate}%
}

\DeclareFieldFormat{citehyperref}{%
  \DeclareFieldAlias{bibhyperref}{noformat}%
  \bibhyperref{#1}}

\DeclareCiteCommand{\cite}[\mkbibparens]
  {\usebibmacro{prenote}}
  {\usebibmacro{citeindex}%
   \printtext[citehyperref]{\usebibmacro{cite}}}
  {\multicitedelim}
  {\usebibmacro{postnote}}

\renewcommand{\mkbibparens}[1]{\mkbibbrackets{#1}}

\renewcommand*{\datebritish}{\renewcommand*{\today}{\number\day\space\ifcase\month\or
  January\or February\or March\or April\or May\or June\or July\or August\or September\or
  October\or November\or December\fi\space\number\year}}

\definecolor{csblue}{HTML}{2E86C1}
\definecolor{csorange}{HTML}{B9770E}
\tikzset{
  cs/box/.style={draw=black!55, rounded corners=2pt, fill=#1, align=center,
    font=\footnotesize, inner sep=3pt, text width=2.55cm, minimum height=1.25cm,
    execute at begin node={\hyphenpenalty=10000\relax\exhyphenpenalty=10000\relax}},
  cs/box/.default=white,
  cs/arr/.style={-{Stealth[length=2.2mm]}, thick, black!70},
  cs/note/.style={font=\scriptsize\itshape, text=black!65},
}
\graphicspath{{figures/}}

\title{Mapping Retailer Assortments onto Aid Categories:\\
Multilingual Product Categorisation on the CPU\\
for Cash and Voucher Assistance}
\author{Mark Nowak\\Conflux Laboratory\\\texttt{mnowak@confluxlab.org}\\ORCID iD: \href{https://orcid.org/0009-0000-2233-1714}{0009-0000-2233-1714}}
\date{\today}

\begin{document}

\maketitle
\thispagestyle{empty}

\begin{abstract}
Restricted cash and voucher assistance delivered through retailers requires every item of each retailer's assortment to be mapped onto the programme's goods categories, repeatedly, at tens of thousands of items per retailer.
Titles are multilingual and noisy, category lists differ between programmes, no labelled data exist in the target lists, and deployment is limited to CPU servers.
We present catsort, a 118-million-parameter multilingual bi-encoder that scores titles against centred prototypes of textual category cards with a hubness correction, so a new catalogue needs one encoding pass and no retraining.
It was trained on one million titles in 126 languages, labelled for GS1 GPC, UNSPSC, ISO~18245 merchant category codes and the Google Product Taxonomy by open-weight language-model judges.
On 2,002-item gold sets it reaches accuracy@1 of 0.37, 0.34 and 0.34 for GPC, UNSPSC and MCC, and 0.32 on merchant Google labels; accuracy@5 is 0.50 to 0.64, and the quarter of answers with the largest margin reaches 0.53 to 0.68.
Hubness correction raised zero-shot accuracy from 0.150 to 0.221, hard negatives gained nine times what 4.7 times more machine-translated data gained, filtering suspect labels hurt while correcting them helped, and rerankers lost 5.5 to 6.6 points under label noise.
The 118~MB INT8 model runs at 60 to 120 titles per second per CPU core; we show how dynamic quantisation makes embeddings depend on batch composition and processor architecture, and how to contain both.
Labels and gold sets come from language models; accuracy on an aid goods taxonomy is not yet measured.

\end{abstract}

\newpage
\setcounter{page}{1}

\section{Introduction}
\label{sec:intro}

Cash and voucher assistance (CVA) gives people affected by crises the means to buy what they need from local markets instead of receiving goods in kind~\cite{calpnetworkGlossaryTerms,calpnetworkStateWorldsCash2023}.
Much of it is unrestricted cash.
A large share, however, is restricted: value vouchers that may be spent only on certain categories of goods, commodity vouchers that entitle the holder to a quantity of a named product, and in-kind distributions run through contracted retailers~\cite{calpnetworkGlossaryTerms,worldfoodprogrammeCashVouchersManual2014}.
In every restricted modality the programme must decide, item by item, what a retailer is allowed to sell against the voucher, and in practice that decision is taken by mapping the retailer's assortment onto the programme's list of eligible goods.

This paper is about that mapping.
We describe where it arises in the programme cycle and why it is too large for manual work, and we present catsort, a multilingual product classifier built to automate it on ordinary CPU servers.

\subsection{The mapping problem in market-based assistance}
\label{sec:intro-problem}

The process below is generic.
We reconstructed it from the requirements and source code of programme-management and retailer-management systems used to deliver CVA, and we describe the principle rather than any particular implementation.

A programme is designed first: its modality, its target population, the value or quantity of assistance and, for restricted modalities, an eligible-goods basket.
The basket is expressed over a goods taxonomy shared across programmes, with top-level sectors such as food, hygiene and water, sanitation and hygiene (WASH) items, household items, clothing, fuel, health, education, shelter materials and livelihood inputs, sub-categories such as grains and flour or menstrual hygiene, and generic products such as maize meal, rice or vegetable oil.
A value voucher permits or restricts whole categories or selected generic products (``from dairy, milk only''); a commodity voucher names one generic product with a quantity in kilograms, litres or pieces and, optionally, a price band.
Retailers are then contracted, which is the operational end of retailer and market assessment~\cite{calpnetworkMinimumStandardMarket2024,worldfoodprogrammeCashVouchersManual2014},
and each one supplies its assortment, typically as a spreadsheet exported from its own stock system.
A single retailer may hold tens of thousands of products; the systems we examined allow up to 65,535 per merchant.

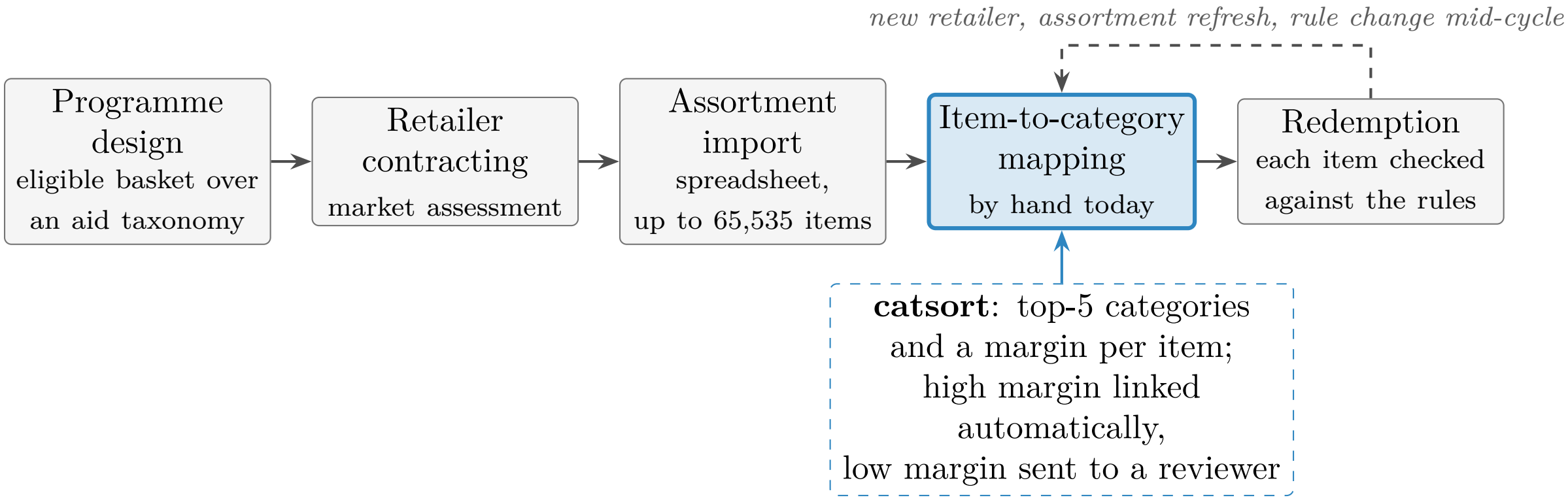
\begin{figure}[htbp]
  \centering
  \resizebox{\linewidth}{!}{%
  \begin{tikzpicture}[node distance=0.42cm]
    \node[cs/box=black!4] (design) {Programme design\\[1pt]\scriptsize eligible basket over\\an aid taxonomy};
    \node[cs/box=black!4, right=of design] (contract) {Retailer\\contracting\\[1pt]\scriptsize market assessment};
    \node[cs/box=black!4, right=of contract] (import) {Assortment import\\[1pt]\scriptsize spreadsheet,\\up to 65,535 items};
    \node[cs/box=csblue!18, draw=csblue, very thick, right=of import] (map) {Item-to-category\\mapping\\[1pt]\scriptsize by hand today};
    \node[cs/box=black!4, right=of map] (redeem) {Redemption\\[1pt]\scriptsize each item checked\\against the rules};
    \draw[cs/arr] (design) -- (contract);
    \draw[cs/arr] (contract) -- (import);
    \draw[cs/arr] (import) -- (map);
    \draw[cs/arr] (map) -- (redeem);
    \draw[cs/arr, dashed] (redeem.north) -- ++(0,0.55) -| node[cs/note, pos=0.25, above]
      {new retailer, assortment refresh, rule change mid-cycle} (map.north);
    \node[cs/box=white, draw=csblue, dashed, below=0.55cm of map, text width=4.6cm] (model)
      {\textbf{catsort}: top-5 categories and a margin per item;\\high margin linked automatically,\\low margin sent to a reviewer};
    \draw[cs/arr, csblue] (model.north) -- (map.south);
  \end{tikzpicture}}
  \caption{Where assortment mapping sits in a restricted CVA programme. Every item must be linked to the programme's taxonomy before it can be redeemed against a voucher, and the link is redone whenever a retailer joins, an assortment changes or the rules change.}
  \label{fig:cva}
\end{figure}

Before that retailer can redeem a single voucher, every item in its assortment has to be linked to the programme's taxonomy, and for commodity vouchers to a generic product in a compatible unit.
An item that is not linked fails every non-empty eligibility rule: it can still be sold, but not against restricted assistance.
The link has to be made again when a new retailer joins, when an assortment is refreshed, and when the programme changes its rules mid-cycle, which the systems allow and apply at once.
Errors cost in two directions.
A restricted item linked to an eligible category leaks assistance to goods the programme or its donors excluded; an eligible item left unlinked or mislinked blocks people from buying what they are entitled to.
In the systems we examined the link was made by hand, one product at a time, from a drop-down list.
Figure~\ref{fig:cva} places this step in the programme cycle.

Several category lists coexist in this setting.
The programme's aid taxonomy is one; each retailer's own store categories are another; standard classifications cover the same goods for other purposes, such as GS1's Global Product Classification for trade~\cite{gs1GlobalProductClassification},
UNSPSC for procurement~\cite{ungmUNSPSC},
COICOP for consumption statistics~\cite{unsdCOICOP2018}
and ISO~18245 merchant category codes for payments~\cite{isoISO18245Merchant2023}.
The scale is easy to underestimate.
National supermarket chains serve as voucher providers in countries with large CVA caseloads (in Türkiye, for example, several national chains are contracted by humanitarian agencies for card- and voucher-based assistance~\cite{cbitwgSummaryNoteFSPTurkiye2025}), and one such chain's assortment, written in the national language with brand names, pack sizes and abbreviations, runs to tens of thousands of lines.
Mapping it by hand onto an aid taxonomy is weeks of work that goes stale as the assortment changes.

\subsection{Why the task is hard}

Product titles as retailers write them mix brand, product, variant, size and pack in one string, abbreviate freely (\emph{BRD WHT 800G}) and come in whatever language and script the market uses.
The target list is a design choice of each programme and differs between programmes and countries, so a classifier with a fixed output layer would have to be retrained for each.
No labelled data exist in a programme's taxonomy when the programme starts.
Categories overlap: in an audit of our model's disagreements with its evaluation labels, a fifth were cases where both answers were defensible (Section~\ref{sec:res-audit}).
Finally, the mapping runs inside the implementing organisation's systems, on CPU servers without accelerators and with modest memory.

\subsection{Approach and contributions}

We treat categorisation as retrieval.
One multilingual bi-encoder embeds product titles and short textual descriptions of categories into the same space, and a title is assigned to the nearest category after a correction for hubness.
Because a category is represented by its text, a new list, such as an aid taxonomy, needs only to be encoded once; no weights change.
We train the encoder on four standard catalogues at once (the Google Product Taxonomy, GS1 GPC, UNSPSC and ISO~18245 MCC) so that it learns product semantics rather than one label set, using about a million titles in 126 languages labelled by open-weight language models, and we ship it as a 118~MB INT8 model in a Rust library with Python and Java bindings.
The contributions are:
\begin{enumerate}
  \item a formulation of assortment-to-programme mapping in restricted CVA as catalogue-agnostic retrieval with an abstention margin, and a description of where it sits in the programme cycle;
  \item a CPU-deployable multilingual classifier for four standard catalogues and for custom catalogues without retraining, reaching accuracy@1 of 0.34 to 0.37 and accuracy@5 of 0.60 to 0.64 on gold sets for GPC, UNSPSC and MCC, with accuracy above 0.53 in the top quarter of answers by margin;
  \item a labelling pipeline with language-model judges and what it taught: whole-tree prompts fail, shortlists work, judges do not reproduce themselves, and correcting noisy labels helps where filtering them hurts;
  \item evidence on what moved quality (hubness correction, multi-catalogue training, hard negatives) and what did not (more machine-translated text, rerankers);
  \item measurements of the CPU path, including two sources of non-determinism in dynamically quantised encoders (batch composition and processor architecture) and how to contain them.
\end{enumerate}

\section{Related work}
\label{sec:related}

\paragraph{Cash and voucher assistance and markets.}
The humanitarian literature defines the modalities and their restrictions~\cite{calpnetworkGlossaryTerms}, tracks the growth of cash~\cite{calpnetworkStateWorldsCash2023} and records agencies' commitments to scale it~\cite{unhcrUNHCRPolicyCashBased2022}.
Comparisons of cash, vouchers and in-kind aid are plentiful~\cite{hidroboCashFoodVouchers2014a,gentiliniOtherSideCoin2016,doocyCashbasedApproachesHumanitarian2017a}, as are evaluations of large programmes such as the Emergency Social Safety Net for refugees in Türkiye~\cite{cetinogluContextualPolicyAnalysis2021,ozlerChildrenMoveProgressive2021,robsonDistributionalImpactsCash2024}.
Market analysis is a minimum standard that precedes the choice of modality and of retailers~\cite{calpnetworkMinimumStandardMarket2024}, and operational guidance covers voucher design, retailer selection and contracting~\cite{worldfoodprogrammeCashVouchersManual2014}.
The retail channel is large: of the USD~3.3 billion one agency transferred as cash-based assistance in 2022, USD~1.1 billion went through retailers against vouchers~\cite{wfpoigInternalAuditCBTRetail2023}.
Supply-chain studies place the retailer inside the CVA chain~\cite{maghsoudiCashVoucherAssistance2023}, and digital delivery is being studied in its own right~\cite{callenCanDigitalAid2025}.
In all of this work the mapping of a retailer's assortment onto the eligible basket appears, if at all, as an operational detail; we found no study of it.

\paragraph{Product categorisation.}
Classifying product titles into a retailer's taxonomy is an established industrial problem~\cite{shenLargescaleItemCategorization2012,kozarevaEveryoneLikesShopping2015,cevahirLargescaleMulticlassHierarchical2016}.
Walmart's Chimera combined learned classifiers with rules and crowd workers~\cite{sunChimera2014}, and the SIGIR eCom 2018 challenge set a public benchmark on Rakuten's catalogue~\cite{linOverviewSIGIR20182018}.
Hierarchical classification has its own methods and metrics~\cite{sillaSurveyHierarchicalClassification2011}; multilingual catalogues have been handled by translating titles first~\cite{tanECommerceProductCategorization2020}.
Neighbouring tasks supply data and techniques: the Web Data Commons corpus of product offers~\cite{primpeliWDCTrainingDataset2019}, contrastive product matching~\cite{peetersSupervisedContrastiveLearning2022}, the multilingual shopping-queries benchmark~\cite{reddyShoppingQueriesDataset2022} and bi-encoders for semantic product search and extreme multi-label matching~\cite{nigamSemanticProductSearch2019,changExtremeMultilabelLearning2021}.
Almost all of this work fixes one label set, the retailer's own, and trains a classification head for it.
Our setting differs in the one respect that matters: the label set is chosen by a programme after the model is trained.

\paragraph{Embedding-based and zero-shot classification.}
Current text-embedding models descend from sentence-level bi-encoders~\cite{reimersSentenceBERTSentenceEmbeddings2019} trained with in-batch negatives~\cite{hendersonEfficientNaturalLanguage2017,oordRepresentationLearningContrastive2018}; they include E5 and its multilingual variant~\cite{wangTextEmbeddingsWeaklySupervised2022,wangMultilingualE5Text2024}, which build on XLM-R and MiniLM~\cite{conneauUnsupervisedCrosslingualRepresentation2020,wangMiniLMDeepSelfAttention2020} and are compared on MTEB~\cite{muennighoffMTEBMassiveText2023}.
Other routes to multilingual sentence embeddings are dual-encoder pre-training and distillation~\cite{fengLanguageagnosticBERTSentence2022,reimersMakingMonolingualSentence2020}.
Mined hard negatives improve dense retrievers~\cite{karpukhinDensePassageRetrieval2020,xiongApproximateNearestNeighbor2020,robinsonContrastiveLearningHard2020}, at the risk of false negatives that must be filtered out~\cite{quRocketQAOptimizedTraining2021}; our hierarchy and also-acceptable guards are filters of that kind.
Assigning an input to the nearest class prototype is the idea of prototypical networks~\cite{snellPrototypicalNetworksFewshot2017}, and scoring texts against descriptions of labels is a standard form of zero-shot classification~\cite{yinBenchmarkingZeroshotText2019}, also used with dual encoders for very large label sets~\cite{guptaDualEncodersExtremeMultiLabel2023}.
Neural confidence scores are poorly calibrated~\cite{guoCalibrationModernNeural2017}; our margin is used as a reject rule in the sense of selective classification~\cite{geifmanSelectiveClassificationDeep2017}, not as a probability.

\paragraph{Hubness.}
In high-dimensional spaces a few points appear among the nearest neighbours of very many queries~\cite{radovanovicHubsSpacePopular2010}, and in zero-shot label retrieval those hubs absorb predictions~\cite{dinuImprovingZeroshotLearning2014}.
Remedies include rescaling distances by neighbourhood statistics or mutual proximity~\cite{schnitzerLocalGlobalScaling2012}, centring~\cite{suzukiCenteringSimilarityMeasures2013,haraLocalizedCenteringReducing2015}, cross-domain similarity local scaling (CSLS)~\cite{conneauWordTranslationParallel2017} and querybank normalisation~\cite{bogolinCrossModalRetrieval2022}; \textcite{feldbauerComprehensiveEmpiricalComparison2019} compare many of them, and \textcite{nielsenHubnessReductionImproves2023} show gains in sentence-embedding spaces.
Contextual embeddings are also anisotropic, and removing the common mean helps~\cite{ethayarajhHowContextualAre2019,muAllbuttheTopSimpleEffective2017}.
Our correction combines global centring with the prototype-side term of CSLS, estimated once on a reference sample of titles.

\paragraph{Language models as annotators.}
Language models can match or exceed crowd workers and, on some tasks, experts at text annotation~\cite{gilardiChatGPTOutperformsCrowd2023,tornbergChatGPT4OutperformsExperts2023}.
As judges they show biases of position and self-preference~\cite{zhengJudgingLLMasaJudgeMTBench2023,wangLargeLanguageModels2023}, and their outputs vary between runs even under nominally deterministic settings~\cite{atilNonDeterminismDeterministicLLM2024}; sampling several answers and taking a vote is the usual way to turn that variation to use~\cite{wangSelfConsistencyImprovesChain2022}.
The judges we used were open-weight models~\cite{openaiGptoss120bGptoss20bModel2025,yangQwen3TechnicalReport2025a}.
Training on such labels is learning with noisy labels~\cite{songLearningNoisyLabels2023}: label errors can be estimated and corrected~\cite{northcuttConfidentLearningEstimating2021}, and errors in test sets distort the comparison of models~\cite{northcuttPervasiveLabelErrors2021}.
Two older results bear on our evaluation.
Several annotators can be combined by modelling each one's error rates~\cite{dawidMaximumLikelihoodEstimation1979}, and annotators shown a pre-annotation tend to keep it~\cite{fortInfluencePreAnnotationPOSTagged2010}, which is why our gold sets were labelled blind and why the one non-blind audit is reported as an indication only.

\paragraph{Product taxonomies.}
The four catalogues we train on are maintained for trade, procurement, payments and advertising~\cite{gs1GlobalProductClassification,ungmUNSPSC,isoISO18245Merchant2023,googleGoogleProductCategory}; COICOP serves consumption statistics~\cite{unsdCOICOP2018}, and retail platforms publish their own~\cite{shopifyShopifysStandardProduct}.
Comparing and mapping such schemes is an old problem in business-to-business data integration~\cite{fenselProductDataIntegration2001,heppQuantitativeAnalysisProduct2007}, and SKOS gives a standard form for concept schemes and the mappings between them~\cite{milesSKOSSimpleKnowledge2009}.

\paragraph{Efficient inference.}
Integer quantisation for inference~\cite{jacobQuantizationTrainingNeural2018a} has been applied to BERT-style encoders with small losses~\cite{zafrirQ8BERTQuantized8Bit2019,kimIBERTIntegeronlyBERT2021} and is surveyed by \textcite{gholamiSurveyQuantizationMethods2021}; distillation gives small encoders of the kind we use~\cite{sanhDistilBERTDistilledVersion2019,wangMiniLMDeepSelfAttention2020}.
We run the model with ONNX Runtime~\cite{onnxruntime}.
This literature reports the accuracy cost of quantisation; it says little about the dependence of dynamically quantised embeddings on batch composition and processor architecture that we measured.

\section{Task and requirements}
\label{sec:task}

The input is one product title as it occurs in a retailer's data: a shop listing, a price-list line, a till receipt or a procurement item, in any language and script.
The output is a ranked list of categories from a catalogue the caller names, each with a score, and a confidence for the list as a whole.
The caller may name several catalogues for the same title.

Four standard catalogues are built in (Table~\ref{tab:catalogues}).
The Google Product Taxonomy is the list merchants use to describe goods to advertising platforms~\cite{googleGoogleProductCategory}.
GS1's Global Product Classification (GPC) classifies goods at the level of the \emph{brick}, a class of products that share essential properties~\cite{gs1GlobalProductClassification}.
UNSPSC is the classification used by public and corporate procurement, here indexed at the level of the \emph{class}~\cite{ungmUNSPSC}.
ISO~18245 defines merchant category codes (MCC), which payment networks attach to merchants rather than to goods~\cite{isoISO18245Merchant2023}.
We use MCC per product, as the kind of merchant that typically sells it (milk to grocery stores, a hammer to hardware stores), which ties a product list to a merchant's business line.

\begin{table}[htbp]
  \centering
  \caption{Built-in catalogues and the level at which they are indexed.}
  \label{tab:catalogues}
  \begin{tabular}{llr}
    \toprule
    Catalogue & Indexed level & Prototypes \\
    \midrule
    Google Product Taxonomy (2021) & every node & 5,595 \\
    GS1 GPC (May 2026) & brick and above & 6,463 \\
    UNSPSC & class and above & 16,780 \\
    ISO 18245 MCC & code & 1,003 \\
    \bottomrule
  \end{tabular}
\end{table}

Four requirements shaped the design.
First, a catalogue that is not built in, such as a programme's aid goods taxonomy or a refined version of a standard one, must work without retraining; this rules out a classification head over a fixed label set.
Second, a title in any language must reach the right category, whose description is in English.
Third, inference runs on CPU-only servers with memory that grows with the catalogues requested, not with all of them.
Fourth, every answer carries a confidence that a caller can threshold, because in the target setting an unattended wrong answer and an unanswered item have different costs.

\section{Method}
\label{sec:method}

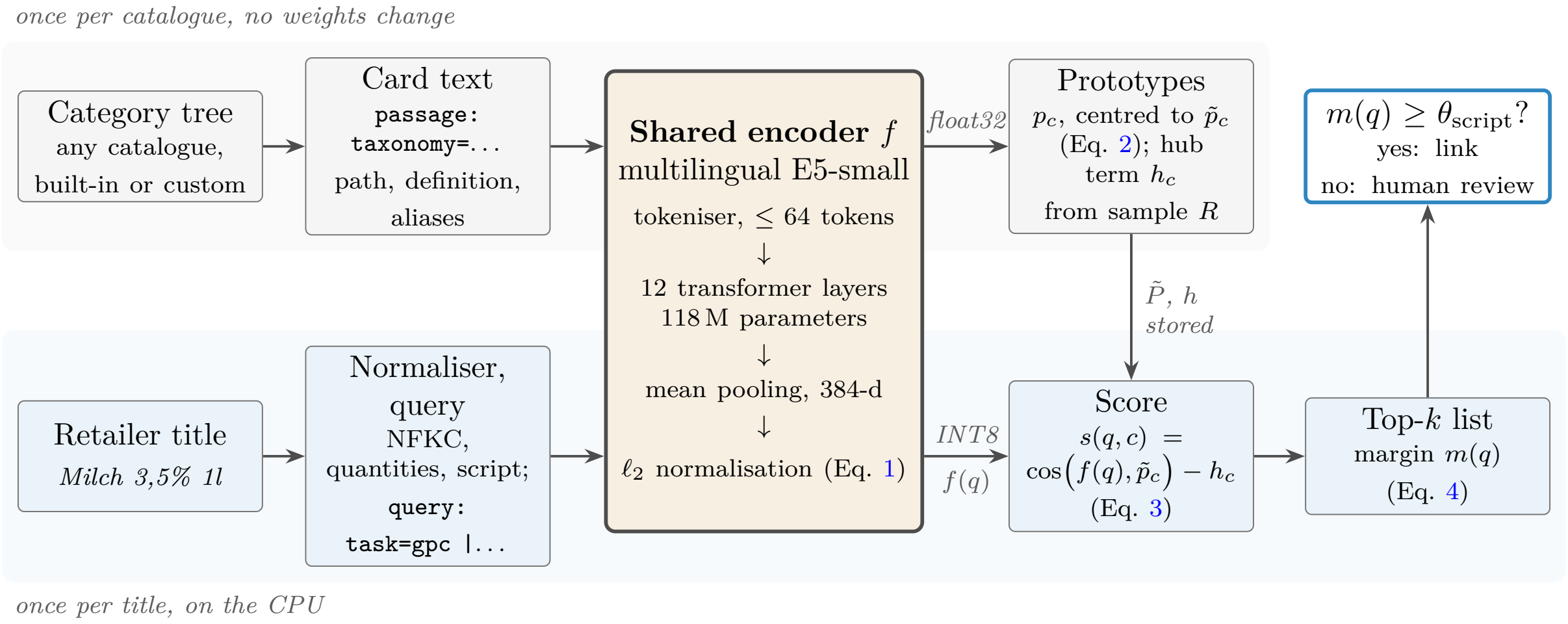
\begin{figure}[htbp]
  \centering
  \resizebox{\linewidth}{!}{%
  \begin{tikzpicture}
    \node[cs/box=black!4] (tree) at (0,1.75) {Category tree\\[1pt]\scriptsize any catalogue,\\built-in or custom};
    \node[cs/box=black!4] (card) at (3.25,1.75) {Card text\\[1pt]\scriptsize\texttt{passage: taxonomy=}\ldots\\path, definition, aliases};
    \node[cs/box=black!4] (proto) at (11.2,1.75) {Prototypes\\[1pt]\scriptsize $p_c$, centred to $\tilde p_c$\\(Eq.~\ref{eq:centre}); hub term $h_c$\\from sample $R$};
    \node[cs/box=csblue!10] (title) at (0,-1.75) {Retailer title\\[1pt]\scriptsize\emph{Milch 3,5\% 1l}};
    \node[cs/box=csblue!10] (query) at (3.25,-1.75) {Normaliser, query\\[1pt]\scriptsize NFKC, quantities, script;\\\texttt{query: task=gpc \textbar}\ldots};
    \node[cs/box=csblue!10] (score) at (11.2,-1.75) {Score\\[1pt]\scriptsize $s(q,c)=\cos\bigl(f(q),\tilde p_c\bigr)-h_c$\\(Eq.~\ref{eq:score})};
    \node[cs/box=csblue!10] (topk) at (14.55,-1.75) {Top-$k$ list\\[1pt]\scriptsize margin $m(q)$\\(Eq.~\ref{eq:margin})};
    \node[cs/box=white, draw=csblue, very thick] (decide) at (14.55,1.75) {$m(q)\ge\theta_{\text{script}}$?\\[1pt]\scriptsize yes: link\\no: human review};
    \node[draw=black!70, very thick, rounded corners=3pt, fill=csorange!12, align=center, font=\footnotesize,
          text width=3.3cm, minimum height=5.2cm,
          execute at begin node={\hyphenpenalty=10000\relax}] (enc) at (7.05,0)
      {\textbf{Shared encoder} $f$\\multilingual E5-small\\[5pt]
       \scriptsize tokeniser, $\le 64$ tokens\\[2pt]$\downarrow$\\[2pt]12 transformer layers\\118\,M parameters\\[2pt]$\downarrow$\\[2pt]
       mean pooling, 384-d\\[2pt]$\downarrow$\\[2pt]$\ell_2$ normalisation (Eq.~\ref{eq:pool})};
    \draw[cs/arr] (tree) -- (card);
    \draw[cs/arr] (card.east) -- (card.east -| enc.west);
    \draw[cs/arr] (enc.east |- proto.west) -- node[cs/note, above] {float32} (proto.west);
    \draw[cs/arr] (title) -- (query);
    \draw[cs/arr] (query.east) -- (query.east -| enc.west);
    \draw[cs/arr] (enc.east |- score.west) -- node[cs/note, above] {INT8} node[cs/note, below] {$f(q)$} (score.west);
    \draw[cs/arr] (proto) -- node[cs/note, right, align=left] {$\tilde P$, $h$\\stored} (score);
    \draw[cs/arr] (score) -- (topk);
    \draw[cs/arr] (topk) -- (decide);
    \begin{scope}[on background layer]
      \node[fit=(tree)(card)(proto), inner sep=5pt, fill=black!2, rounded corners=4pt,
            label={[cs/note, anchor=south west]north west:once per catalogue, no weights change}] {};
      \node[fit=(title)(query)(score)(topk), inner sep=5pt, fill=csblue!4, rounded corners=4pt,
            label={[cs/note, anchor=north west]south west:once per title, on the CPU}] {};
    \end{scope}
  \end{tikzpicture}}
  \caption{Architecture of catsort. Category cards and product titles pass through the same encoder; cards are encoded once per catalogue in float32 and stored with their centre and hub terms, titles are encoded at request time by the INT8 graph. The margin between the two best categories decides whether an answer is accepted or sent for review.}
  \label{fig:arch}
\end{figure}

Figure~\ref{fig:arch} shows the whole path from a category tree and a title to an accepted or reviewed answer; the subsections follow it from left to right.

\subsection{Categories as text}

Every category becomes a short text, its \emph{card}, made of the catalogue name, the path from the root to the node, the definition where the catalogue supplies one, and known aliases.
A product becomes a query that names the catalogue being asked about:
\begin{quote}\small\raggedright
query: task=gpc \textbar{} Milch 3,5\% 1l\\
passage: taxonomy=gpc \textbar{} path=Food/\allowbreak{}Beverage \textgreater{} Milk/\allowbreak{}Butter/\allowbreak{}Cream/\allowbreak{}Yogurts/\allowbreak{}Cheese/\allowbreak{}Eggs/\allowbreak{}Substitutes \textgreater{} Milk/\allowbreak{}Milk Substitutes \textgreater{} Milk (Perishable) \textbar{} def=\ldots
\end{quote}
(The second line is the card of the GPC brick for perishable milk; its definition is truncated here.)
The \texttt{query:} and \texttt{passage:} prefixes are those the base encoder was trained with~\cite{wangTextEmbeddingsWeaklySupervised2022}.
The task field lets one encoder answer different questions about the same title; nothing in the model is specific to a catalogue.
Titles are normalised before encoding, by one specification implemented identically in every runtime: Unicode NFKC folding, removal of invisible and control characters, unification of quotes and dashes, canonical quantities (``1 L'', ``1,0 l'' and ``1 litre'' all become ``1l''), and relocation of article numbers to the end of the title, where they remain a weak signal rather than noise in the middle.
Case is preserved, because the encoder can use it.
The normaliser also reports the dominant writing system among 24 scripts.

\subsection{Encoder}

The encoder is multilingual E5-small~\cite{wangMultilingualE5Text2024},
a 12-layer transformer with 384-dimensional mean-pooled, length-normalised outputs and about 118 million parameters, of which most sit in the multilingual vocabulary.
For an input $x$ with tokens $t_1,\ldots,t_T$, attention mask $a_t$ and last-layer states $h_t$, the embedding is the masked mean, normalised to unit length:
\begin{equation}
  \label{eq:pool}
  f(x) = \frac{\bar h}{\lVert \bar h \rVert}, \qquad \bar h = \frac{\sum_{t=1}^{T} a_t\, h_t}{\sum_{t=1}^{T} a_t}, \qquad T \le 64 ,
\end{equation}
so that a dot product between two embeddings is their cosine similarity.
Inputs are truncated at 64 tokens; evaluation titles average 32 tokens and 3.6 per cent are truncated.
We chose the small model for the deployment budget, not for accuracy; Section~\ref{sec:disc-cpu} discusses what that choice costs.

\subsection{Prototypes and scoring}
\label{sec:scoring}

Each category $c$ is represented by the embedding of its card, $p_c = f(\mathrm{card}_c)$, computed once.
Raw cosine similarity between a query and these prototypes performs poorly on a large taxonomy.
On Google with the base encoder, accuracy@1 was 0.150: short, generic cards from the upper levels sat near the centre of the embedding space and attracted arbitrary queries, so that first-level nodes were predicted 13.7 times more often than they occur and the average winning card was 76 characters long against 110 for the taxonomy.
This is the hubness phenomenon of high-dimensional nearest-neighbour search~\cite{radovanovicHubsSpacePopular2010,feldbauerComprehensiveEmpiricalComparison2019}.
We apply two corrections.
Prototypes are centred on their mean $\mu$ and renormalised,
\begin{equation}
  \label{eq:centre}
  \tilde p_c = \frac{p_c - \mu}{\lVert p_c - \mu \rVert}, \qquad \mu = \frac{1}{|C|}\sum_{c \in C} p_c ,
\end{equation}
and each prototype's mean similarity to a reference sample $R$ of product titles is subtracted from its score,
\begin{equation}
  \label{eq:score}
  s(q, c) = \cos\bigl(f(q), \tilde p_c\bigr) - h_c, \qquad h_c = \frac{1}{|R|} \sum_{r \in R} \cos\bigl(f(r), \tilde p_c\bigr).
\end{equation}
The second term is the prototype-side half of cross-domain similarity local scaling (CSLS)~\cite{conneauWordTranslationParallel2017},
with the mean taken over the whole reference sample rather than over a nearest-neighbour set.
$R$ must not overlap the evaluation data; a few thousand training titles suffice, and the correction stops changing at about 3,000.
Together the two corrections raised zero-shot Google accuracy@1 from 0.150 to 0.221, and calibrating on a disjoint sample gave the same result as calibrating on the evaluation queries (0.221 against 0.220).
Averaging scores along the path from the root, an obvious way to use the hierarchy, lowered accuracy to 0.078, because shallow ancestors dilute the signal of the leaf.
The hierarchy is therefore used only to back off to a parent, not for scoring.

The answer is the list of categories ranked by $s$, and the confidence is the margin
\begin{equation}
  \label{eq:margin}
  m(q) = s(q, c_{(1)}) - s(q, c_{(2)}),
\end{equation}
the gap between the best and second-best category.
A small margin means the model hesitated between neighbours, which is where most errors are.
A new catalogue requires its cards to be written, encoded once, and its centre and hub terms computed from a reference sample; no weights change.

\section{Data and labels}
\label{sec:data}

\subsection{Titles}

No corpus of product titles labelled against GPC, UNSPSC or MCC exists, and only one public corpus is labelled against Google.
Training titles therefore came from unlabelled pools.
The Web Data Commons product corpus, schema.org offers extracted from the Common Crawl~\cite{primpeliWDCTrainingDataset2019},
supplied 24.8 million titles in 15.4 million clusters of offers for the same product, 857,000 of which span two or more languages.
Its normalised download variant turned out to have every non-ASCII character removed, which damaged between 40 and 75 per cent of tokens in German, French, Polish, Swedish, Czech and Hungarian and removed every non-Latin script; we replaced it with the non-normalised variant, which restored 933,828 Cyrillic, 180,978 Japanese kana and 130,853 Han-script titles.
Further sources were public procurement item lines from seven countries (the United States, Peru, Paraguay, Australia, Colombia, Chile and the Dominican Republic), the Shopify product catalogue~\cite{shopifyShopifysStandardProduct},
Amazon's shopping queries data set~\cite{reddyShoppingQueriesDataset2022},
Open Food Facts,\footnote{\url{https://world.openfoodfacts.org}}
and synthetic titles for categories with few real examples.
All evaluation products were removed from every training file by normalised title and by offer cluster.

The main training corpus holds 1,003,002 rows in 126 languages (Table~\ref{tab:corpus}); English accounts for 476,000, followed by Spanish, German, French, Italian and Russian.
For the Google catalogue it is complemented by 38,355 Shopify products with merchant labels, 112,620 synthetic titles for 3,536 sparse categories, and 185,855 Open Food Facts products mapped to Google through a category crosswalk.

Table~\ref{tab:provenance} states which model produced which part of the data.
Synthetic titles make up 30.6 per cent of the main corpus.
They were written by the open-weight gpt-oss-120b~\cite{openaiGptoss120bGptoss20bModel2025} in 18 languages, from a prompt holding the target category's card and its siblings, and then labelled by the same model as judge over the full tree, so the label is the judge's reading of the title rather than the category it was written for.
The 112,620 synthetic Google titles came from an earlier round with Qwen3-Coder-30B-A3B~\cite{yangQwen3TechnicalReport2025a}, in English and Russian, and keep the category they were written for.
Claude Opus 5.5 (Anthropic) was used only to build the evaluation sets and to audit training labels (Section~\ref{sec:eval}); none of its answers is a training label.

\begin{table}[htbp]
  \centering
  \small
  \caption{Provenance of the data and of its labels.}
  \label{tab:provenance}
  \begin{tabularx}{\linewidth}{>{\raggedright\arraybackslash}X r >{\raggedright\arraybackslash}X}
    \toprule
    Part & Size & Produced by \\
    \midrule
    Web titles (Web Data Commons) & 578,386 rows & titles from the web; labels by gpt-oss-120b \\
    Procurement item lines, seven countries & 117,463 rows & public records; labels by gpt-oss-120b \\
    Synthetic titles, main corpus & 307,153 rows & written and labelled by gpt-oss-120b \\
    Label correction pass & 599,969 labels changed & gpt-oss-120b \\
    Synthetic Google titles & 112,620 rows & written by Qwen3-Coder-30B-A3B \\
    Shopify products & 38,355 rows & merchant labels \\
    Open Food Facts products & 185,855 rows & category crosswalk (retrieval, then a language model adjudicates) \\
    \midrule
    Gold sets for GPC, UNSPSC and MCC & 2,002 products & Claude Opus 5.5 (6,006 decisions) \\
    Tail gold sets & 1,107 decisions & Claude Opus 5.5 \\
    Audit of training labels & 937 decisions & Claude Opus 5.5 \\
    Hand audit of disagreements & 103 items & one human annotator \\
    \bottomrule
  \end{tabularx}
\end{table}

\begin{table}[htbp]
  \centering
  \caption{Labelled rows and distinct codes per catalogue in the main training corpus (1,003,002 rows; a row may carry labels for several catalogues).}
  \label{tab:corpus}
  \begin{tabular}{lrr}
    \toprule
    Catalogue & Labelled rows & Distinct codes \\
    \midrule
    Google Product Taxonomy & 316,030 & 5,498 \\
    GS1 GPC & 598,443 & 6,327 \\
    UNSPSC & 510,564 & 5,309 \\
    MCC & 248,293 & 361 \\
    \bottomrule
  \end{tabular}
\end{table}

\subsection{Labelling with language-model judges}
\label{sec:judges}

Labels were produced by open-weight large language models acting as judges~\cite{gilardiChatGPTOutperformsCrowd2023,zhengJudgingLLMasaJudgeMTBench2023},
served on two local GPU nodes and on rented accelerators.
Three design decisions came from measurement on 103 hand-adjudicated disagreements (Section~\ref{sec:res-judges}).
Putting a whole category tree into the prompt failed: a 30-billion-parameter mixture-of-experts model reading the 5,595-node Google tree agreed with the human verdict on 3.9 per cent of cases and invented codes of the right shape in consecutive runs.
Showing the retriever's top 50 instead raised agreement to 45.6 per cent, and declaring the shortlist codes as an enumeration in the output grammar made catalogue-wide invention impossible.
Every answer echoes its title, which catches answers that drift to a neighbouring product in a batched request.

For the four-catalogue corpus the judge was a 120-billion-parameter open-weight model~\cite{openaiGptoss120bGptoss20bModel2025} reading the full trees, with a medium reasoning budget (a low budget lost six correct answers in 103 and doubled refusals).
The judge is not deterministic: at temperature zero, re-running an unchanged prompt returned the same code for 57 of 88 titles, a consequence of batch-dependent arithmetic in a mixture-of-experts model served with continuous batching~\cite{atilNonDeterminismDeterministicLLM2024}.
Every prompt comparison was therefore run with both arms fresh.
A fill round topped up every card to about 40 labelled titles, using procurement lines, matching web titles and synthetic titles.

Finally, a shortlist correction pass asked the judge to choose again between the label in the corpus and the previous model's five best candidates.
It replaced 57 per cent of GPC, 52 per cent of UNSPSC, 49 per cent of MCC and 48 per cent of Google labels and, on audited training rows, raised agreement with an independent labeller by 8 to 25 points (Section~\ref{sec:res-labels}).
The final corpus takes the corrected labels for Google, GPC and MCC and the original ones for UNSPSC, where correction measured worse on the head of the distribution.

\section{Training}
\label{sec:training}

Training has two stages, both with the multiple-negatives ranking loss~\cite{hendersonEfficientNaturalLanguage2017,reimersSentenceBERTSentenceEmbeddings2019},
a softmax over the in-batch similarity matrix in which each query's own card is the positive and every other card in the batch is a negative.
For a batch of $B$ pairs $(q_i, c_i)$ the loss is
\begin{equation}
  \label{eq:mnrl}
  \mathcal{L} = -\frac{1}{B}\sum_{i=1}^{B} \log
  \frac{\exp\bigl(\lambda \cos(f(q_i), f(c_i))\bigr)}
       {\sum_{c \in \mathcal{C}_B} \exp\bigl(\lambda \cos(f(q_i), f(c))\bigr)},
  \qquad \mathcal{C}_B = \{c_1,\ldots,c_B\} \cup \bigcup_{j=1}^{B} N(q_j),
\end{equation}
with scale $\lambda = 20$, the library default~\cite{reimersSentenceBERTSentenceEmbeddings2019}; the mined sets $N(q_j)$ stay empty until the second stage.
In the first stage the model saw 1,293,061 query--card pairs for four epochs at a learning rate of $2\times10^{-5}$ in bfloat16.
Two batching rules matter.
A batch never contains the same card twice, because with only a few hundred MCC cards a repeated card would serve as a false negative for its own products, and no card contributes more than 500 pairs, so that a few very common categories do not dominate.

\begin{figure}[htbp]
  \centering
  \begin{tikzpicture}[node distance=0.55cm]
    \node[cs/box=black!4] (pool) {Title pools\\[1pt]\scriptsize web offers, procurement\\lines, synthetic titles};
    \node[cs/box=black!4, right=of pool] (judge) {Judge labels\\[1pt]\scriptsize gpt-oss-120b, full trees;\\fill rounds to $\approx$40\\titles per card};
    \node[cs/box=black!4, right=of judge] (corr) {Shortlist correction\\[1pt]\scriptsize judge re-chooses among\\the label and a model's\\top 5};
    \node[cs/box=black!4, right=of corr] (corpus) {Training corpus\\[1pt]\scriptsize 1.0\,M rows, 126 languages;\\corrected Google, GPC, MCC,\\original UNSPSC};
    \node[cs/box=csorange!12, below=1.25cm of pool] (s1) {Stage 1\\[1pt]\scriptsize Eq.~\ref{eq:mnrl}, in-batch\\negatives; 4 epochs,\\$2\times10^{-5}$};
    \node[cs/box=csorange!12, right=of s1] (mine) {Mining\\[1pt]\scriptsize top 100 of the stage-1\\index, guarded\\(Eq.~\ref{eq:negset})};
    \node[cs/box=csorange!12, right=of mine] (s2) {Stage 2\\[1pt]\scriptsize Eq.~\ref{eq:mnrl} plus 3 hard\\negatives per pair;\\2 epochs, $1\times10^{-5}$};
    \node[cs/box=csblue!10, right=of s2] (export) {Release\\[1pt]\scriptsize ONNX, INT8 queries\\(7-bit weights);\\float32 prototypes};
    \draw[cs/arr] (pool) -- (judge);
    \draw[cs/arr] (judge) -- (corr);
    \draw[cs/arr] (corr) -- (corpus);
    \draw[cs/arr] (corpus.south) -- ++(0,-0.45) -| (s1.north);
    \draw[cs/arr] (s1) -- (mine);
    \draw[cs/arr] (mine) -- (s2);
    \draw[cs/arr] (s2) -- (export);
    \draw[cs/arr, dashed] (s2.north) -- node[cs/note, pos=0.3, left, align=right] {an earlier\\model's top 5} (corr.south);
    \node[cs/box=white, draw=black!55, dashed, below=0.75cm of mine, xshift=1.55cm, text width=6.4cm] (gold)
      {Claude Opus 5.5, blind: gold and tail sets, audit of training rows\\[1pt]\scriptsize evaluation only, never a training label};
  \end{tikzpicture}
  \caption{Data and training pipeline. Labels come from an open-weight judge and are corrected once with a trained model's shortlist; the encoder is trained in two contrastive stages and exported for the CPU. The independent labeller builds evaluation data only.}
  \label{fig:pipeline}
\end{figure}
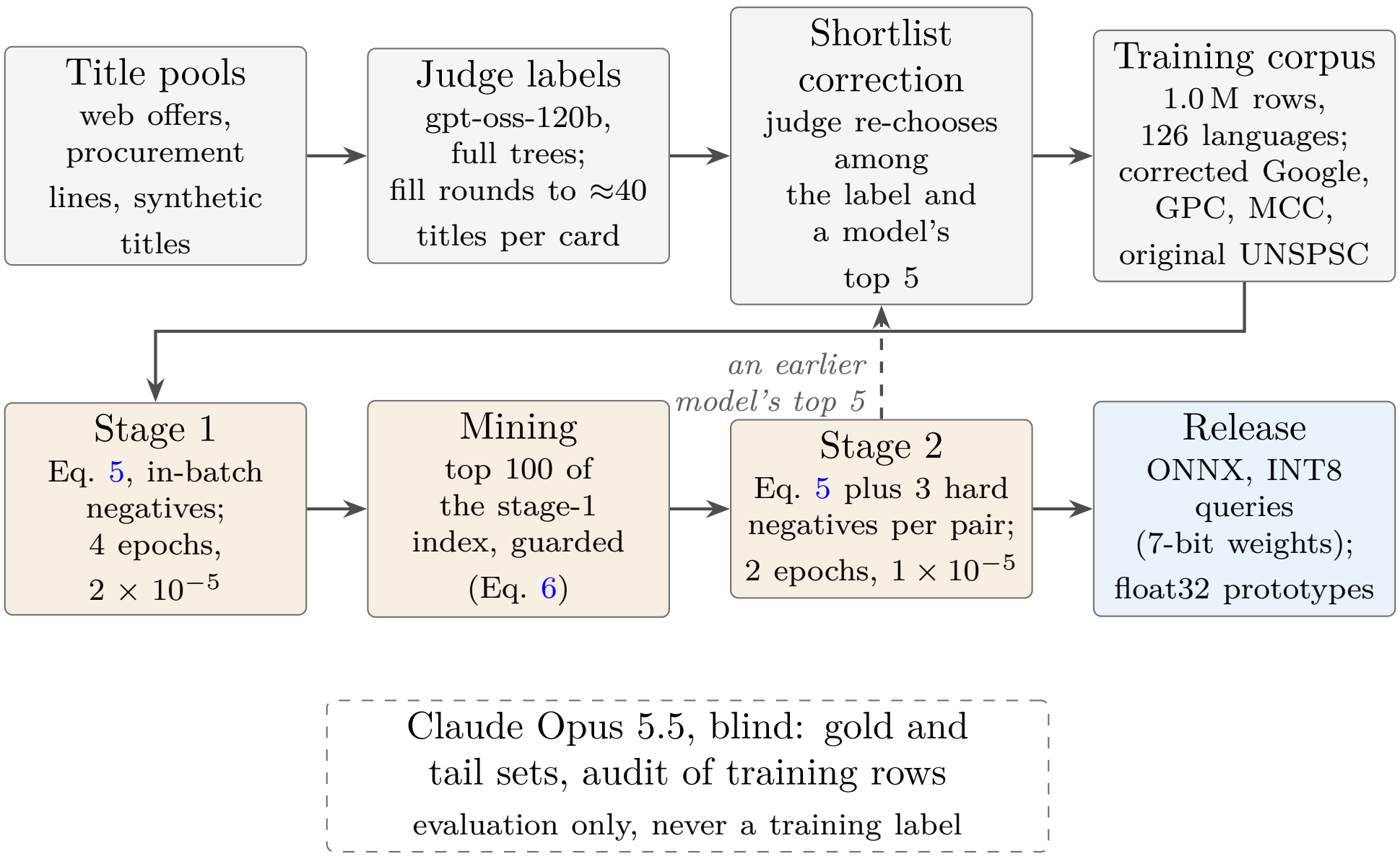

The second stage adds mined hard negatives~\cite{karpukhinDensePassageRetrieval2020,xiongApproximateNearestNeighbor2020}.
For each pair, three negatives are drawn from the top 100 categories retrieved by the first-stage model, subject to three guards: no ancestor, descendant or sibling of the positive; a score no higher than 0.85 times the positive's; and no code the judge recorded as also acceptable.
With $f_1$ the first-stage encoder, $\mathrm{Top}_{100}(q)$ its hundred best categories, $c^{+}$ the labelled category and $\mathrm{Acc}(q)$ the codes recorded as also acceptable, the negatives are drawn from
\begin{equation}
  \label{eq:negset}
  \begin{split}
    N(q) \subseteq \bigl\{\, c \in \mathrm{Top}_{100}(q) :{} & c \notin \mathrm{Anc}(c^{+}) \cup \mathrm{Desc}(c^{+}) \cup \mathrm{Sib}(c^{+}) \cup \mathrm{Acc}(q), \\
    & \cos\bigl(f_1(q), f_1(c)\bigr) \le 0.85 \cos\bigl(f_1(q), f_1(c^{+})\bigr) \,\bigr\}, \qquad |N(q)| = 3 .
  \end{split}
\end{equation}
In an earlier Google-only run these guards rejected 48 per cent of all candidates, 4.7 million on hierarchy and 11.4 million on score.
The second stage runs two epochs at $1\times10^{-5}$.
The final model was trained on one rented H200 accelerator; earlier models were trained on a single NVIDIA GB10 node.
Figure~\ref{fig:pipeline} summarises the data and training pipeline.

\section{Evaluation}
\label{sec:eval}

Google is evaluated on 3,000 products from the Shopify catalogue with their merchant-assigned categories, which are noisy and often stop at a coarse level.
GPC, UNSPSC and MCC are evaluated on 2,002 multilingual products in 22 languages, with non-food goods over-represented.
Each was labelled blind by an independent and stronger language model, Claude Opus 5.5 (Anthropic), run as a set of agents; it saw the title, five to seven shuffled candidates without their sources (every judge answer and an encoder's top five) and could search the whole catalogue; it chose a code outside every candidate in 14 to 21 per cent of the 6,043 decisions of this pass (5,106 on evaluation products, the rest on audited training rows).
Three hundred disputed products had been arbitrated the same way beforehand, which completes the 6,006 decisions of the gold sets.
Because an encoder's top five were among the candidates, the gold sets may lean towards encoder answers.
The 652 products (934 decisions) in which the labeller went outside every candidate are free of that bias, and we report hierarchical F1 and accuracy@5 on them (accuracy@1 is close to zero by construction).
Rare categories are evaluated on a tail set of products whose categories had fewer than 40 real training examples, labelled the same way (500 each for GPC and UNSPSC, 107 for MCC).

We report accuracy@1 and accuracy@5, hierarchical F1 over the ancestor sets of the predicted and reference codes~\cite{sillaSurveyHierarchicalClassification2011},
and, for multilingual behaviour, cross-lingual agreement: the share of product pairs, the same product in two languages, that receive the same code.
Cohen's kappa~\cite{cohenCoefficientAgreementNominal1960}
stays within 0.02 of raw agreement in every comparison because the label space is large, so we report raw agreement.
For $n$ products with reference codes $y_i$, ranked answers $\hat y_{i,1}, \hat y_{i,2}, \ldots$ and $\mathrm{A}(y)$ the set of a code and its ancestors below the root,
\begin{gather}
  \label{eq:acck}
  \mathrm{acc@}k = \frac{1}{n}\sum_{i=1}^{n} \mathbf{1}\bigl[\, y_i \in \{\hat y_{i,1},\ldots,\hat y_{i,k}\} \,\bigr], \\
  \label{eq:hf}
  hP = \frac{\sum_i \lvert \mathrm{A}(\hat y_{i,1}) \cap \mathrm{A}(y_i) \rvert}{\sum_i \lvert \mathrm{A}(\hat y_{i,1}) \rvert}, \quad
  hR = \frac{\sum_i \lvert \mathrm{A}(\hat y_{i,1}) \cap \mathrm{A}(y_i) \rvert}{\sum_i \lvert \mathrm{A}(y_i) \rvert}, \quad
  hF_1 = \frac{2\, hP\, hR}{hP + hR} ,
\end{gather}
so hierarchical F1 gives partial credit to an answer in the right branch, and accuracy@5 is the share of products whose correct category appears among five suggestions.
One standard error is about 1.0 point on the gold sets, 0.8 points on Shopify, 2 points on the GPC and UNSPSC tails and 5 points on the MCC tail.
Most comparisons come from single training runs.

\section{Deployment on the CPU}
\label{sec:deploy}

The encoder is exported to ONNX and quantised dynamically to INT8~\cite{jacobQuantizationTrainingNeural2018a,onnxruntime},
with weights restricted to seven bits in the released version for reasons given in Section~\ref{sec:res-cpu}.
Weights are quantised once, symmetrically per output channel $k$; activations are quantised at run time, asymmetrically to eight bits, from the range of the whole input tensor $X$:
\begin{equation}
  \label{eq:quant}
  \begin{aligned}
    \hat W_k &= s_k \operatorname{round}\!\left(W_k / s_k\right), &
    s_k &= \frac{\max\lvert W_k \rvert}{2^{b-1}-1}, \\
    \hat X &= s_X \bigl(q_X - z_X\bigr),\; q_X = \operatorname{round}\!\left(X / s_X\right) + z_X, &
    s_X &= \frac{\max(0,\max X) - \min(0,\min X)}{255},
  \end{aligned}
\end{equation}
with $b = 8$, or $b = 7$ in the released version, and $z_X$ the zero point that maps $\min(0,\min X)$ to zero.
Because $s_X$ is taken over the whole tensor, padding included, a title's embedding depends on the other titles in its batch (Section~\ref{sec:res-cpu}).
Category prototypes are computed by the float32 model and stored with the centre and hub vectors of Equations~\ref{eq:centre} and~\ref{eq:score}: encoding the long GPC cards with the INT8 graph cost six points of GPC accuracy, whereas queries are short.
A single Rust library carries normalisation, tokenisation, the ONNX runtime (linked statically) and prototype search, and is wrapped for Python and the Java virtual machine, so that a consumer installs neither Python nor a separate inference runtime.
Golden-vector tests hold the three runtimes to identical normalisation (359 of 359 cases), identical search results (codes exact, scores within $2\times10^{-5}$) and identical embeddings within $10^{-4}$ on one processor architecture.
Titles are encoded one at a time by default (Section~\ref{sec:res-cpu}).
For Google, margin thresholds are calibrated per writing system as coverage--accuracy curves, keyed by the script that the normaliser detects in the title, so that no language identifier has to ship with the model.

\section{Results}
\label{sec:results}

\subsection{Accuracy of the final model}
\label{sec:res-final}

Table~\ref{tab:final} reports the final model against the model trained with the same recipe on the same corpus with uncorrected labels.
On the three gold sets the final model reaches accuracy@1 of 0.369 (GPC), 0.339 (UNSPSC) and 0.335 (MCC); on the 3,000 Shopify products with merchant-assigned Google categories it reaches 0.323.
The corrected labels change the head of the distribution by at most 1.4 points and help the tail most in GPC: GPC tail accuracy rises from 0.360 to 0.402 and UNSPSC tail from 0.298 to 0.320, while the MCC tail moves from 0.542 to 0.551, well inside its standard error of five points.

\begin{table}[htbp]
  \centering
  \caption{Accuracy@1 of the final model and of the same recipe trained on uncorrected labels. Float32 weights. One standard error is about 1.0 point on the gold sets, 2 points on the GPC and UNSPSC tails, 5 points on the MCC tail and 0.8 points on Shopify.}
  \label{tab:final}
  \begin{tabular}{lrrr}
    \toprule
    Evaluation set & $n$ & Uncorrected labels & Final model \\
    \midrule
    GPC, gold & 2,002 & 0.355 & \textbf{0.369} \\
    UNSPSC, gold & 2,002 & \textbf{0.340} & 0.339 \\
    MCC, gold & 2,002 & \textbf{0.337} & 0.335 \\
    GPC, tail & 500 & 0.360 & \textbf{0.402} \\
    UNSPSC, tail & 500 & 0.298 & \textbf{0.320} \\
    MCC, tail & 107 & 0.542 & \textbf{0.551} \\
    Google, Shopify merchant labels & 3,000 & 0.315 & \textbf{0.323} \\
    \bottomrule
  \end{tabular}
\end{table}

The released INT8 artefact, encoding one product at a time, gives accuracy@1 and accuracy@5 of 0.351 and 0.631 on GPC, 0.328 and 0.597 on UNSPSC, 0.327 and 0.638 on MCC, and 0.327 and 0.504 on Google.
Hierarchical F1 lies between 0.46 and 0.56.
For a reviewer working from a list of five suggestions, the correct category is on the screen for 60 to 63 per cent of products in the three standard catalogues and for about half of them in Google.
On the 652 gold products (934 decisions) where the independent labeller chose a code outside every candidate it had been shown (a subset free of the anchoring discussed in Section~\ref{sec:eval}), hierarchical F1 is 0.237 for GPC, 0.128 for UNSPSC and 0.206 for MCC.

\subsection{What moved accuracy}
\label{sec:res-progression}

\begin{figure}[htbp]
  \centering
  \includegraphics[width=\linewidth]{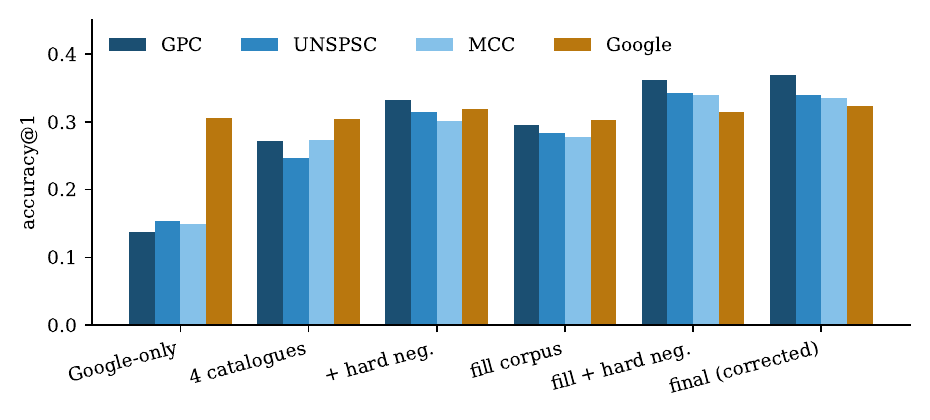}
  \caption{Accuracy@1 through the training history: GPC, UNSPSC and MCC on the 2,002-item gold sets, Google on 3,000 Shopify products with merchant labels.}
  \label{fig:progression}
\end{figure}

Figure~\ref{fig:progression} and Table~\ref{tab:progression} follow the model through its training history on the gold sets.

\begin{table}[htbp]
  \centering
  \caption{Accuracy@1 on the gold sets through the training history (float32). Each row starts from the model above it unless stated. A later evaluation of the fill-corpus model with hard negatives gave 0.359, 0.336 and 0.335; we could not trace the difference, which is within about one standard error.}
  \label{tab:progression}
  \begin{tabular}{lrrrr}
    \toprule
    Model & GPC & UNSPSC & MCC & Google \\
    \midrule
    Google-only training & 0.137 & 0.154 & 0.149 & 0.306 \\
    Four catalogues, contrastive stage & 0.272 & 0.246 & 0.273 & 0.305 \\
    \quad + hard negatives & 0.333 & 0.314 & 0.302 & \textbf{0.319} \\
    Four catalogues, fill corpus & 0.296 & 0.284 & 0.278 & 0.303 \\
    \quad + hard negatives & 0.362 & \textbf{0.342} & \textbf{0.339} & 0.314 \\
    Final: corrected labels + hard negatives & \textbf{0.369} & 0.339 & 0.335 & 0.323 \\
    \bottomrule
  \end{tabular}
\end{table}

\begin{figure}[htbp]
  \centering
  \includegraphics[width=0.62\linewidth]{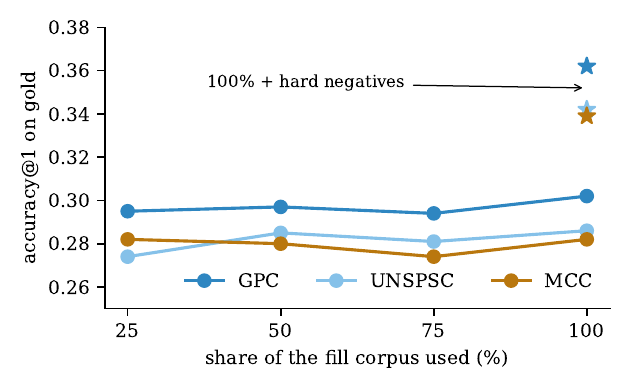}
  \caption{Learning curve on the gold sets: accuracy@1 after training on 25 to 100 per cent of the fill corpus (contrastive stage only), and after adding the hard-negative stage to the full corpus (stars).}
  \label{fig:learning}
\end{figure}

Training on four catalogues at once raised accuracy in GPC, UNSPSC and MCC by 60 to 100 per cent while Google stayed where it was (0.306 against 0.305), so one encoder serves several catalogues without paying for it on the first.
The hard-negative stage added between 5.8 and 6.8 points on the head of each catalogue from either corpus, with one exception: MCC on the smaller corpus gained 2.9.
Data volume did much less.
In a learning-curve run that added 25, 50, 75 and 100 per cent of the fill corpus, GPC gold accuracy moved within one point between the 25 and 100 per cent arms (0.295, 0.297, 0.294 and 0.302), and the fill corpus on its own moved MCC gold by 0.5 points against 3.7 once the hard-negative stage was applied to it (Figure~\ref{fig:learning}).

The tail behaves differently.
The fill rounds raised GPC tail accuracy by 5.2 points and UNSPSC tail by 10.6, although the judge's own labels in those rare categories agree with the independent labeller only 23 per cent (GPC), 33 per cent (UNSPSC) and 54 per cent (MCC) of the time.
A label that is wrong at code level still points the encoder at the right neighbourhood of the taxonomy.

\subsection{Labels: correction against filtering}
\label{sec:res-labels}

Two ways of dealing with judge noise were tested with the same training recipe.
Filtering removes rows whose label the current model ranks tenth or lower among all categories; on the audited training rows this drops 18 per cent of the judge's labels, 85 per cent of which are wrong, and keeps 94 per cent of the correct ones.
Every filtered variant lost accuracy (Table~\ref{tab:filter}): GPC fell from 0.302 to between 0.266 and 0.282, MCC from 0.282 to between 0.258 and 0.265.
Even the synthetic titles, whose labels agree with the independent labeller only 30 per cent of the time, were worth 0.6 to 0.8 points.

\begin{table}[htbp]
  \centering
  \caption{Filtering suspect labels by encoder rank. Accuracy@1 on the gold sets and on Shopify; same recipe for all rows.}
  \label{tab:filter}
  \begin{tabular}{lrrrr}
    \toprule
    Training corpus & GPC & UNSPSC & MCC & Google \\
    \midrule
    Full corpus (control) & \textbf{0.302} & 0.286 & \textbf{0.282} & \textbf{0.308} \\
    Judge and synthetic labels filtered at rank 10 & 0.282 & 0.286 & 0.264 & 0.305 \\
    \quad and fill and procurement labels at rank 20 & 0.266 & 0.271 & 0.258 & 0.297 \\
    Judge labels filtered, synthetic rows removed & 0.280 & \textbf{0.291} & 0.265 & 0.306 \\
    Synthetic rows removed, nothing filtered & 0.294 & 0.280 & 0.275 & 0.307 \\
    \bottomrule
  \end{tabular}
\end{table}

\begin{figure}[htbp]
  \centering
  \includegraphics[width=\linewidth]{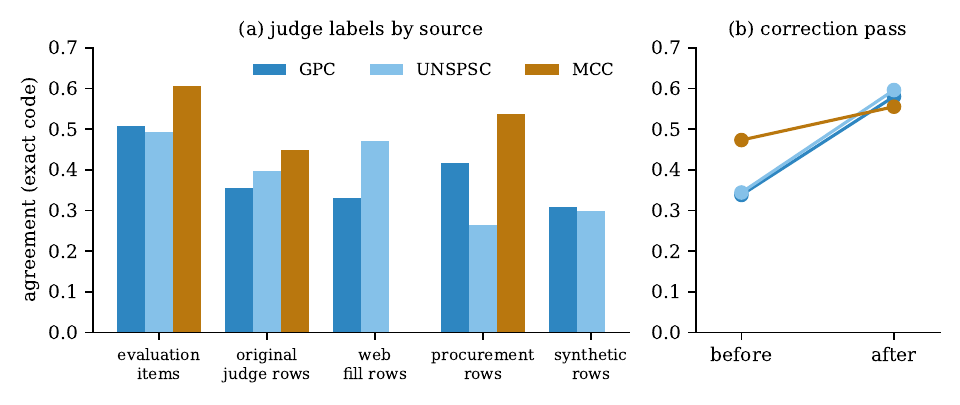}
  \caption{Agreement of the judge's labels with the independent labeller. (a) By source of the training row and on evaluation items; synthetic and web rows carry no MCC label. (b) On audited training rows before and after the shortlist correction pass.}
  \label{fig:labels}
\end{figure}

Correction worked where filtering failed.
The shortlist pass, in which the judge chooses again between the corpus label and the previous model's five best candidates, raised the judge's agreement with the independent labeller on training rows from 0.338 to 0.580 for GPC, from 0.344 to 0.596 for UNSPSC and from 0.473 to 0.555 for MCC, and replaced roughly half of all labels (Figure~\ref{fig:labels}).
Because both the correction pass and the gold sets draw candidates from an encoder, part of any gain on gold may be shared anchoring.
Two checks are free of it.
On Shopify's merchant labels the corrected corpus gains 1.2 points; on the outside-the-list subset GPC hierarchical F1 rises from 0.200 to 0.226 and accuracy@5 from 0.111 to 0.168, and MCC from 0.212 to 0.225 and from 0.114 to 0.199.
UNSPSC is the exception: correction lowered its head accuracy by 1.8 points while raising its tail by 3.2, which is why the final corpus keeps UNSPSC's original labels and takes the corrected ones for the other three catalogues.
In an intermediate run that corrected only GPC, MCC and Google labels, the UNSPSC tail still gained 2.8 points over uncorrected training, which suggests that corrected GPC labels taught the shared encoder something about the neighbouring catalogue.

\subsection{Judges}
\label{sec:res-judges}

\begin{figure}[htbp]
  \centering
  \includegraphics[width=\linewidth]{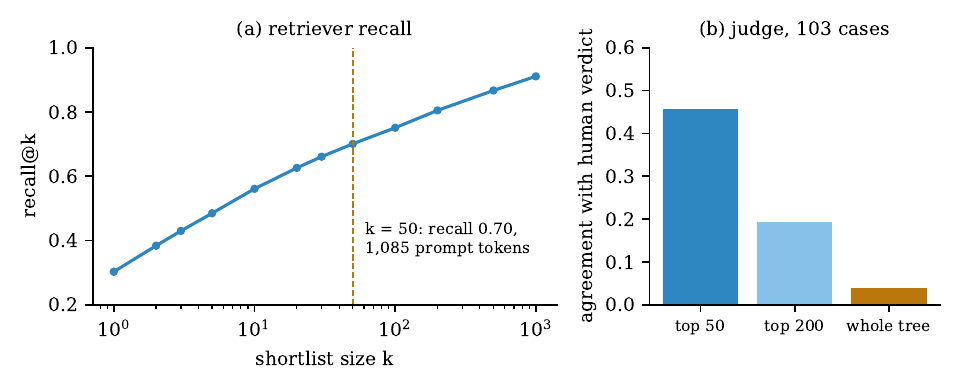}
  \caption{Shortlists for the judge. (a) Recall@$k$ of the Google-only retriever on 9,587 Google evaluation rows; 50 candidates cost about 1,085 prompt tokens against 121,431 for the whole taxonomy. (b) Agreement of a 30-billion-parameter judge with the human verdict on 103 hard cases, by what it was shown.}
  \label{fig:recall}
\end{figure}

The design of the labelling prompt mattered more than the choice of model.
On the 103 hand-adjudicated disagreements, the same 30-billion-parameter mixture-of-experts judge~\cite{yangQwen3TechnicalReport2025a} agreed with the human verdict 3.9 per cent of the time when given the whole Google tree and 45.6 per cent when given the retriever's top 50; at a shortlist of 200 it fell back to 19.4 per cent because answers drifted to a neighbouring product's list.
With 103 cases the standard error is about 4.9 points, so only the whole-tree against shortlist gap and the collapse at 200 are statistically meaningful.
The shortlist size trades recall against prompt length (Figure~\ref{fig:recall}): the retriever's top 50 contain the reference category for 70 per cent of Google rows at about 1,085 prompt tokens, against 91 per cent at 1,000 candidates and 121,431 tokens for the whole tree.

The production judge, given the full tree, agreed with the independent labeller on 0.507 (GPC), 0.494 (UNSPSC) and 0.607 (MCC) of evaluation items, and on 0.584, 0.553 and 0.592 in shortlist mode.
Re-running an unchanged prompt at temperature zero over 100 already-labelled titles returned the same code for 57 of 88, which sets a noise floor of roughly 35 per cent for any comparison that does not re-run both arms.

\subsection{Where multilingual quality came from}
\label{sec:res-multilingual}

Before the four-catalogue work, two levers were compared on Google with cross-lingual agreement as the measure: the share of product pairs, the same product described in two languages, that receive the same code.
Expanding machine-translated training pairs~\cite{kuduguntaMADLAD400MultilingualDocumentLevel2023} 4.7-fold, from 574,047 pairs over 13 languages to 1,264,667 over 98, moved agreement@1 from 0.2720 to 0.2782 and took 134 minutes of training against 47.5.
A hard-negative stage moved it by 0.055 from either starting point (0.2720 to 0.3289 and 0.2782 to 0.3335) in 42 minutes, with Cyrillic agreement up 2.5 points at 3.1 standard errors.
English accuracy did not change within noise in either experiment.

Agreement is a ranking property, and the standing gap between accuracy@1 and accuracy@5 is a ranking failure; hard negatives attack ranking directly, whereas parallel text repeats a decision the labels never contained.
The audit of the translated data points the same way.
Of 322 languages attempted beyond the base encoder's training set, 23 per cent produced usable translations, against 92 per cent for the 61 languages inside it.
Judging translations on cross-lingual sentence similarity alone would have inverted that verdict, because untranslated output is maximally similar to its source: Shona scored 0.938 while keeping 91 per cent of its English words.

How results are averaged also decides which model looks better.
Latin script holds 90.9 per cent of the available cross-lingual pairs, so the micro average is close to Latin quality, and in one comparison the micro and macro-over-scripts averages ranked two models in opposite order.

\subsection{Rerankers}
\label{sec:res-rerank}

With accuracy@1 at 0.306 and accuracy@5 at 0.490 for the Google-only model, a cross-encoder reranker over the retriever's shortlist looked like the largest remaining lever.
Three attempts that differed in objective, training distribution and initialisation all lost (Table~\ref{tab:rerank}).

\begin{table}[htbp]
  \centering
  \caption{Cross-encoder rerankers over the retriever's shortlist, Google, 3,000 Shopify products.}
  \label{tab:rerank}
  \begin{tabular}{lrr}
    \toprule
    Configuration & Accuracy@1 & Against retrieval \\
    \midrule
    Retrieval alone & \textbf{0.3060} & -- \\
    Pointwise binary cross-entropy, mined negatives & 0.2513 & $-5.5$ \\
    Listwise loss, real shortlists & 0.2410 & $-6.5$ \\
    Listwise loss, real shortlists, fine-tuned initialisation & 0.2397 & $-6.6$ \\
    \bottomrule
  \end{tabular}
\end{table}

Three configurations landing within a point of each other suggest a property of the data rather than of the hyper-parameters.
Our reading, which we did not test directly, is that a cross-encoder fits each product--category pair and memorises the arbitrary choice the labels make between defensible siblings, whereas a contrastive bi-encoder averages it out.

\subsection{What accuracy@1 measures}
\label{sec:res-audit}

An earlier Google-only model disagreed with its evaluation labels on 69.4 per cent of rows.
We adjudicated 103 of those disagreements, stratified by taxonomic distance between the two answers and reweighted to the full set.
The model was wrong in 61.5 per cent of them; both answers were defensible (parent and child, or siblings) in 19.2 per cent; the label was wrong and the model right in 15.0 per cent; and 4.3 per cent of titles could not be answered by anyone.
Counting label errors in the model's favour lifts accuracy@1 from the measured 0.306 to 0.410, and counting defensible ties as well lifts it to 0.543.
A product labelled \emph{Sunchokes} whose title reads ``Grilled Marinated Whole Artichokes'' and which the model placed under \emph{Artichokes} is typical of the second and third groups; ``Mini Stretcher Bars'' placed under \emph{Nutrition Bars} is typical of the first.
The audit had one judge who could see the model's answer, so it indicates where the measurement is weak rather than replacing it.

\subsection{Confidence}
\label{sec:res-confidence}

\begin{figure}[htbp]
  \centering
  \includegraphics[width=0.68\linewidth]{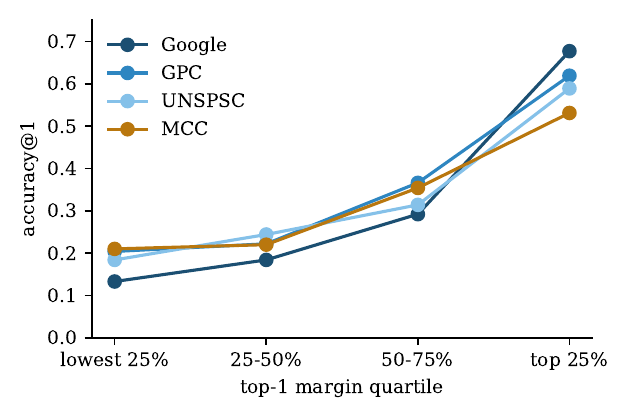}
  \caption{Accuracy@1 of the released model by quartile of the top-1 margin, on the evaluation sets of each catalogue.}
  \label{fig:margin}
\end{figure}

The margin between the first and second scores separates reliable from unreliable answers in every catalogue (Figure~\ref{fig:margin}).
In the top quarter of products by margin, accuracy@1 is 0.677 for Google, 0.619 for GPC, 0.589 for UNSPSC and 0.531 for MCC; in the bottom quarter it is between 0.133 and 0.210.
Answering automatically only the top quarter roughly doubles accuracy (GPC from 0.353 to 0.619), and answering half of the products gives about 0.49 for GPC and 0.48 for Google.

A single threshold does not serve every script equally.
On an earlier multilingual Google set, a threshold set for 50 per cent coverage raised Latin-script accuracy from 0.210 to 0.320 and Arabic-script accuracy from 0.096 to 0.145, but would answer most Latin titles and few Arabic ones; per-script thresholds keep coverage within 12.4 per cent of its target inside Latin script and 5.8 per cent inside Arabic.
The released Google prototypes therefore carry one coverage curve per script, keyed by the script the normaliser detects in the title.

\subsection{Running on the CPU}
\label{sec:res-cpu}

\paragraph{Quantisation.}
On the final model, dynamic INT8 cost nothing measurable on Google: accuracy@1 was 0.3223 in float32, 0.3240 in INT8 at batch size one and 0.3197 at batch size 64.
Across the four catalogues the released INT8 artefact is 0.3 to 1.6 points below float32 (GPC 1.6, Google 0.7, MCC 0.6, UNSPSC 0.4) at a quarter of the size, 118~MB against about 470~MB.
Two attempts at static quantisation failed outright, with cosine similarity to the float embedding of $-0.03$ and 0.44.

\paragraph{Embeddings depend on the batch.}
Dynamic quantisation derives each activation's scale from the tensor's range at run time, padding included, so a title's embedding depends on the longest title in its batch.
The same title encoded alone and inside a batch agreed to a cosine of 0.935 for a short string and 0.994 for a long one; the float graph gives 1.000.
Short titles (till receipts and point-of-sale lines) are distorted most, because they carry the most padding.
Encoding one title at a time removes the effect and costs little: on six ARM cores, batch sizes of 1, 8, 32, 64 and 256 gave 82.5, 92.0, 89.7, 70.2 and 80.0 titles per second, so batching buys at most 11 per cent.

\paragraph{Answers depend on the CPU.}
The same INT8 graph gives slightly different answers on different processors, because quantised matrix kernels take different instruction paths.
Against an AMD EPYC reference, an Intel Xeon with AVX-512 VNNI agreed on the top-1 answer for 79.5 to 82.9 per cent of products and an ARM64 Graviton3 for 79.0 to 83.2 per cent with 8-bit weights.
Quantising weights to seven bits raised the agreement to 99.0--99.3 per cent and 95.6--96.6 per cent (99.5 to 100 per cent within the top three) without changing accuracy; the float32 graph agrees exactly.

\begin{figure}[htbp]
  \centering
  \includegraphics[width=0.72\linewidth]{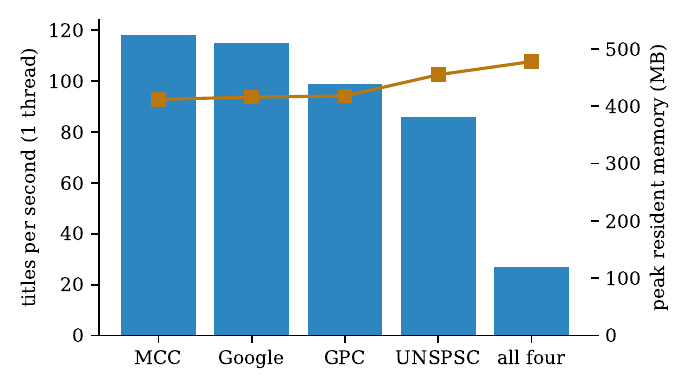}
  \caption{Throughput (bars, one thread, one title at a time) and peak resident memory (line) by catalogue selection, Intel Core i5-12500T.}
  \label{fig:cpu}
\end{figure}

\paragraph{Speed and memory.}
On a 35~W desktop processor (Intel Core i5-12500T), with one thread and one title at a time, the Rust runtime classified 118 titles per second against MCC, 115 against Google, 99 against GPC and 86 against UNSPSC, starting in 0.6 to 0.7~s and peaking at 412 to 455~MB of resident memory (Figure~\ref{fig:cpu}).
The encoder and runtime account for about 400~MB; prototypes add from 1.5~MB (MCC) to about 27~MB (UNSPSC).
Each further catalogue costs a full encoding, because the query names its catalogue, so all four together run at 27 titles per second.
Batching 32 titles was slower (68 titles per second on Google), and so was giving one encoder twelve threads (71).

On servers, throughput comes from one single-threaded encoder per core.
With the released model on eight-vCPU cloud instances, one worker served 72 to 79 GPC requests per second at a median latency of 11.7 to 12.7~ms, and eight workers served 343 (AMD EPYC), 424 (Intel Xeon) and 551 (Graviton3) requests per second, between 0.15 and 0.37~US dollars per million requests.
On a 16-core EPYC, throughput grew from 63 to 786 requests per second between one and sixteen workers.
The float32 graph, which would give identical answers on every processor, serves 37 to 67 per cent fewer requests and needs about 250~MB more per encoder.

\section{Discussion}
\label{sec:discussion}

\subsection{Using the model in a programme cycle}
\label{sec:disc-use}

The model fits the cycle of Section~\ref{sec:intro-problem} at one point: after a programme has fixed its eligible-goods basket and before a contracted retailer can redeem, and again whenever an assortment or a rule changes.
We propose, without having evaluated it end to end, the following use.
The programme's goods taxonomy is written as cards (category path, a one-line definition and a few example products) and encoded once.
The retailer's assortment is classified against it.
Answers above a margin threshold are accepted; the rest go to a person together with the model's five best candidates, and with accuracy@5 above 0.6 in the standard catalogues the right category is usually already on that person's screen.
Accepted links are stored, and only new or changed items are classified on the next refresh.

The threshold is where programme policy enters.
Letting a restricted item through and blocking an eligible one have different costs, and different programmes will weigh them differently; the margin turns that judgement into one number.
Answering only the top quarter of items by margin roughly doubled accuracy in every catalogue we measured.

The standard catalogues are useful beside the aid taxonomy.
An MCC answer describes the kind of merchant that sells an item, which can be checked against the business line a retailer declares at onboarding.
GPC and UNSPSC answers give a route to crosswalks with consumption statistics and procurement systems~\cite{unsdCOICOP2018,ungmUNSPSC}.

What we have not measured is the model's accuracy on an aid goods taxonomy.
No labelled set exists for one, and the requirement that a catalogue unseen in training works without retraining has not been tested on any held-out catalogue.
That is the first experiment the application needs.

\subsection{What the CPU constraint costs}
\label{sec:disc-cpu}

The model is imperfect, and part of the reason is where it has to run.
The deployment target, CPU servers inside the implementing organisation's infrastructure with modest memory, fixed the model class before any experiment: a 118-million-parameter encoder, 384 dimensions, 64 tokens, titles only, INT8, one title at a time.

The cost of the CPU path itself turned out to be small.
Quantisation lost between 0.3 and 1.6 points, and the deterministic setting (one title at a time) was also the fast one.
The larger cost is capacity.
Larger encoders and cross-encoder rerankers were the obvious levers; the rerankers lost, for reasons that have more to do with label noise than with size, and larger encoders were not trained, so we cannot say how much accuracy the size limit costs.
We expect a larger encoder, or a language model in the loop, to raise accuracy@1 and to break the budget of roughly 60 to 120 titles per second per core in about 0.4~GB.
The language-model judges that produced our labels agree with an independent labeller on 55 to 60 per cent of shortlist decisions on accelerators.
That suggests a hybrid in which the CPU model handles the bulk and the low-margin remainder goes to a person or, where infrastructure allows, to a larger model.

\subsection{Label noise sets the ceiling}
\label{sec:disc-noise}

Every label in this work, training and evaluation alike, came from a language model.
The production judge agrees with a stronger, independent labeller on half to three fifths of evaluation items, and reproduces only about two thirds of its own codes on a second run.
The gold sets were labelled from candidate lists that included an encoder's top five.
Four consequences follow.
Differences of a point or two in flat accuracy cannot be read.
True accuracy is probably well above measured accuracy: the hand audit put it between 0.41 and 0.54 where 0.306 was measured, although with one judge who could see the model's answer.
Rerankers, which fit individual pairs, fail where a contrastive objective averages over noise.
And it pays to correct labels rather than to drop suspect ones, because a wrong code usually points to a neighbouring category, which is still a useful direction for an embedding~\cite{songLearningNoisyLabels2023}.
The single most valuable missing asset is a human gold set: about 3,000 items labelled by two independent annotators with agreement measured by Cohen's kappa~\cite{cohenCoefficientAgreementNominal1960}.

\subsection{Lessons that transfer}

Several findings are not specific to products.
Hubness correction is not optional for prototype retrieval over thousands of categories; without it the upper levels of the tree win.
A mid-sized language-model judge should not be shown a whole tree, and even the 120-billion-parameter judge, which could read one, agreed more often with the independent labeller when it chose from a shortlist (0.584 against 0.507 on GPC); the shortlist should be enforced by the output grammar, the judge should echo the item it is answering, and both arms of any comparison should be re-run, because its own answers move.
Its self-reported confidence was useless in one run, where 198 of 198 judgements came back as high.
Data must be audited before labelling: a ``normalised'' download of a large web corpus had silently removed every accented letter.
How results are averaged over scripts can reverse a ranking between two models.
And a dynamically quantised encoder is not a pure function of its input: its output depends on what else is in the batch and on the processor's instruction set, which matters for anyone who compares embeddings across machines or caches them.

\subsection{Limitations}
\label{sec:limitations}

\begin{enumerate}
  \item No human-annotated gold set exists; all labels are produced by language models, and the gold sets are anchored on an encoder's candidates, with the outside-the-list subset as a partial control.
  \item Accuracy on an aid goods taxonomy, and on any catalogue held out of training, is unmeasured.
  \item The model has not been evaluated on real retailer assortments from humanitarian operations; Turkish, Arabic and Ukrainian are among 126 training languages but have no dedicated evaluation.
  \item Only titles are used; descriptions, images, prices and units are not, so the unit check required by commodity vouchers stays outside the model.
  \item The hand audit had one judge who saw the model's answer, 103 items and an earlier Google-only model.
  \item Larger encoders, quantisation-aware training and vocabulary pruning (projected to shrink the encoder from 113 to 69~MB) were not carried out.
  \item Most comparisons come from single runs without repeated seeds.
  \item The weights are proprietary and not released; the training data include web-crawled titles and share-alike databases that could not be redistributed, and catalogue texts carry their publishers' terms.
\end{enumerate}

\subsection{Responsible use}

The model decides, or helps decide, what people may buy with assistance.
Errors that block eligible goods fall on recipients, who rarely see why a purchase was refused.
We therefore regard it as decision support for the staff who map assortments, gated by a margin and backed by human review, not as an unattended enforcement mechanism.
No personal data are involved: the inputs are product titles and catalogue texts.

\section{Conclusion}
\label{sec:conclusion}

Restricted assistance delivered through retailers depends on a step that is rarely described: every item of every contracted retailer's assortment has to be mapped onto the programme's goods categories, and mapped again whenever the assortment or the rules change.
At the size of a national supermarket chain's assortment, the step is too large for manual work.

We built catsort to automate it.
One multilingual encoder of 118 million parameters scores product titles against textual cards of categories, so a programme's own taxonomy can be added by encoding its cards, without retraining.
Trained on about a million titles in 126 languages labelled by language-model judges, it reaches accuracy@1 of 0.34 to 0.37 and accuracy@5 of 0.60 to 0.64 on gold sets for GS1 GPC, UNSPSC and ISO~18245 MCC, 0.32 on merchant labels for the Google Product Taxonomy, and above 0.53 in the quarter of answers with the largest margin.
It runs on a CPU at 60 to 120 titles per second per core in about 0.4~GB of memory.

Hubness correction, training on several catalogues at once, hard negatives and the correction of noisy labels moved accuracy.
More machine-translated text, filtering of suspect labels and cross-encoder rerankers did not.
Two results are still unmeasured: accuracy on an aid goods taxonomy, and accuracy on any catalogue held out of training.
Adding a programme's taxonomy without retraining is therefore a property of the design, not yet a measured result.
Three things are needed next: a human-annotated gold set with two annotators, an evaluation against a real aid goods taxonomy and real retailer assortments, and a measured comparison with a larger encoder against the CPU budget.

The code, model and data are proprietary and kept in private repositories; the training corpus also contains web-crawled and share-alike material that could not be redistributed.
The model and the data are held on Hugging Face as private repositories, \url{https://huggingface.co/confluxlab/catsort} and \url{https://huggingface.co/datasets/confluxlab/catsort-data}; they are not publicly accessible, and access is granted only by agreement with Conflux Laboratory.

\newpage
\printbibliography[title=References]

\newpage
\appendix
\section{Training settings}
\label{app:training}

\begin{table}[htbp]
  \centering
  \caption{Training settings of the final model.}
  \label{tab:hparams}
  \small
  \begin{tabularx}{\linewidth}{@{}>{\raggedright\arraybackslash}p{0.22\linewidth}>{\raggedright\arraybackslash}X>{\raggedright\arraybackslash}X@{}}
    \toprule
    Setting & Contrastive stage & Hard-negative stage \\
    \midrule
    Base model & multilingual E5-small & output of the contrastive stage \\
    Loss & multiple-negatives ranking & multiple-negatives ranking \\
    Training pairs & 1,293,061 & same corpus plus 0.28 million Google-only rows \\
    Negatives & in-batch & in-batch plus 3 mined per pair \\
    Mining pool & -- & top 100 of the stage-one index \\
    Mining guards & -- & hierarchy; score ratio 0.85; also-acceptable codes \\
    Epochs & 4 & 2 \\
    Learning rate & $2\times10^{-5}$ & $1\times10^{-5}$ \\
    Precision & bfloat16 & bfloat16 \\
    Maximum input length & 64 tokens & 64 tokens \\
    Batch rules & no repeated text; at most 500 pairs per card & as stage one \\
    \bottomrule
  \end{tabularx}
\end{table}

\section{Rules for language-model judges}
\label{app:judges}

The rules below were each adopted after a measurement described in Sections~\ref{sec:judges} and~\ref{sec:res-judges}.
\begin{enumerate}
  \item Show a shortlist of about 50 candidates from a retriever rather than the whole tree; a 30-billion-parameter judge failed on whole trees, and a 120-billion-parameter judge read them but agreed less often than from a shortlist.
  \item Declare the shortlist codes as an enumeration in the output grammar, so that a code outside it cannot be decoded.
  \item Require the judge to echo each title it answers, to catch answers attached to the wrong item of a batch.
  \item Build the instructions for each request from the catalogues it actually carries; an instruction to leave a catalogue empty when nothing fits, harmless across four catalogues, became permission not to answer when only one was sent (empty answers fell from 9.7 per cent to zero once it was replaced by ``climb to the nearest correct parent or answer with low confidence'').
  \item Keep the model's reasoning; a lower reasoning budget lost six correct answers in 103 and doubled refusals.
  \item Set the output-token limit high enough that no answer is cut off, and check the server's count of truncated responses rather than the client's.
  \item Re-run both arms of every comparison, because the judge reproduces only about two thirds of its own codes.
\end{enumerate}

\section{Data sources and terms}
\label{app:data}

\begin{table}[htbp]
  \centering
  \caption{Sources of training titles and their terms.}
  \label{tab:sources}
  \small
  \begin{tabularx}{\linewidth}{@{}>{\raggedright\arraybackslash}X r >{\raggedright\arraybackslash}p{0.3\linewidth}@{}}
    \toprule
    Source & Rows & Terms \\
    \midrule
    Web Data Commons product titles (Common Crawl) & 411,455 & Common Crawl terms; titles only \\
    \quad near-duplicates inheriting a label & 90,608 & as above \\
    \quad further titles labelled directly & 76,323 & as above \\
    Synthetic titles from an open-weight model & 307,153 & no third-party rights claimed \\
    California public procurement & 32,623 & open data, attribution \\
    Chile public procurement & 18,556 & public information, attribution \\
    Colombia public procurement & 18,204 & open data \\
    Peru public procurement & 15,067 & CC BY 4.0 \\
    Paraguay public procurement & 13,616 & CC BY 4.0 \\
    Australian public procurement & 9,738 & CC BY 3.0 AU \\
    Dominican Republic public procurement & 9,659 & ODbL 1.0 \\
    Shopify product catalogue & 38,355 & Apache 2.0 \\
    Open Food Facts & 185,855 & ODbL 1.0 \\
    \bottomrule
  \end{tabularx}
\end{table}

The rows above Shopify sum to the 1,003,002 rows of the main corpus; Shopify and Open Food Facts are the Google-only additions.
The base encoder is released under the MIT licence.
The category catalogues keep their publishers' terms; the ISO~18245 code list was read from a purchased copy of the standard.
Code, model weights and data are held in private repositories of the author's laboratory and can be made available on request, subject to the terms above.
The model is at \url{https://huggingface.co/confluxlab/catsort} and the data at \url{https://huggingface.co/datasets/confluxlab/catsort-data}; both repositories are private, so the links open only for accounts that have been granted access.

\end{document}